\documentclass{article}

\usepackage{arxiv}

\renewcommand{\undertitle}{}
\renewcommand{\headeright}{}
\renewcommand{\shorttitle}{Composable and Exact Context Parallelism for Million-Token LLM Training}

\usepackage[utf8]{inputenc}
\usepackage[T1]{fontenc}
\usepackage{amsmath,amssymb,amsfonts}
\usepackage{graphicx}
\usepackage{booktabs}
\usepackage{multirow}
\usepackage{xcolor}
\usepackage{algorithm}
\usepackage{algpseudocode}
\usepackage{url}
\usepackage{microtype}
\usepackage{hyperref}
\hypersetup{colorlinks=true,linkcolor=blue,citecolor=blue,urlcolor=blue}

\usepackage{etoolbox}
\AtBeginEnvironment{thebibliography}{\setlength{\itemsep}{0pt}\setlength{\parsep}{0pt}}

\newcommand{\cpm}{\mathrm{CP}}
\newcommand{\bigO}{\mathcal{O}}

\title{Composable and Exact Context Parallelism\\for Million-Token LLM Training}

\author{
  Honghao Ma \\
  Huawei Technologies \\
  \texttt{mahonghao1@huawei.com} \\
  \And
  Hengmao Zhang \\
  Huawei Technologies \\
  \texttt{zhanghengmao@huawei.com} \\
}

\date{}

\begin{document}
\maketitle

\begin{abstract}
Training large language models on sequences of one million tokens is now
routine, but the blocks that process them are not: a single model may alternate
between softmax attention, block-sparse attention driven by a learned indexer,
linear attention with a chunked delta rule, a vision tower, and lookup tables
holding tens of billions of parameters. Context parallelism (CP) is what makes
such sequences fit. Different modules, however, require different dependencies
and partitioning choices. We focus on \emph{the sequence each module's correct
computation relies on}. We formalize this dependency as a per-module contract,
map six classes of model modules onto five CP schemes, and show that every class
admits a formulation numerically exact with respect to the whole sequence, while
the cost structures differ sharply. Because a real model uses several schemes in one
training step, we state seven correctness conditions for composing them, each
illustrated by an observed failure. We also address vision towers, which we
shard by image, and lookup tables, which we shard by row; exchanging the tokens
across each shard boundary keeps every n-gram window identical to the
whole-sequence computation. For sparse
attention we show how a global-index constraint forces selection into global
coordinates, and give a localized formulation whose communication scales with
the number of selected tokens, not with sequence length. Across seven models, we tailor the partitioning scheme to each model's structure
in order to reach one million tokens: the reported runs select a scheme per
module and reach 512K--1024K tokens within 30--60 GB per rank and, at equal
sequence length, halves memory and step time relative to a single scheme.
\end{abstract}


\section{Introduction}
\label{sec:intro}

Long-context training exposes sequence length as a scaling dimension alongside
model size. Activations, attention intermediates, and output logits can exceed
device memory even when parameters are sharded. Context parallelism (CP) splits
the sequence across ranks, with established approaches including head-axis
exchange, blockwise communication, and combinations of sequence and head
partitioning~\cite{jacobs2023deepspeedulyssesoptimizationsenabling,%
liu2023ringattentionblockwisetransformers,%
gu2024loongtrainefficienttraininglongsequence,%
fang2024uspunifiedsequenceparallelism}. Existing training frameworks provide these patterns as a single setting for the whole model: Ulysses head exchange, ring attention, or KV-AllGather along the sequence. None of them is specialized to the module structure of a hybrid model.

Hybrid models complicate this picture. A single training step can combine full
attention, sparse selection, linear attention with recurrent state, and a vision
tower, while its input may contain fixed-length sequences, packed documents, or
interleaved images and text. These modules do not require the same information
from other sequence shards. Moreover, distributing tokens across ranks does
not by itself eliminate large \emph{local} intermediates: logits, expert
dispatch buffers, visual position embeddings, and operator workspaces can each
become the peak-memory bottleneck.

We organize the design around the tokens each module's correct computation
relies on and the information needed at shard boundaries. The resulting approach combines module-specific CP
schemes with local memory and operator optimizations, rather than treating one
communication pattern as a solution for the whole model. To reach one million
tokens on these models, we tailor the partitioning scheme to each model's
structure: plans that select a scheme for each module reach 1024K within
30--60 GB per rank.
The goal is to support long-sequence training while preserving the model's
dependencies and training semantics. For each run reported in
Section~\ref{sec:eval}, we validate numerical agreement and evaluate
performance.

\paragraph{Contributions.}
\begin{itemize}
  \item An evaluation on seven models at up to 1024K tokens. Existing frameworks
        provide only the conventional context-parallel schemes (Ulysses head
        exchange, ring attention, KV-AllGather) and apply one of them to the whole
        model. To reach one million tokens, our approach tailors the partitioning
        scheme to each model's structure, selects a scheme for each module, and
        reaches 1024K within
        30--60 GB per rank and, at equal sequence
        length, halves memory and step time relative to a single scheme
        (Section~\ref{sec:eval}).
  \item A taxonomy that relates module dependencies, partition axes,
        boundary state, and packing rules to candidate CP schemes
        (Section~\ref{sec:taxonomy}).
  \item A design that combines algorithm, partitioning strategy, memory,
        communication, data, and operator optimizations, distinguishing
        cross-rank dependency handling from local peak-memory reduction
        (Section~\ref{sec:overview}).
  \item Module-specific formulations and composition conditions for combining
        these schemes within a training step, including sparse and recurrent
        attention, vision, and lookup modules
        (Sections~\ref{sec:modules} and~\ref{sec:composition}).
\end{itemize}

We adopt the recurrent-state formulation for linear attention
from~\cite{flashlinearattentioncp} and use it inside a heterogeneous model
alongside other CP schemes. Section~\ref{sec:pack} discusses packing,
Section~\ref{sec:impl} memory optimization, and Section~\ref{sec:eval} the evaluation.

\section{Background and Motivation}
\label{sec:motivation}

\subsection{Heterogeneous dependencies and data}
Long-sequence training must fit both the model and its sequence-dependent
working set into finite accelerator memory. Conventional dense attention has
quadratic sequence-dependent computation, and materializing its attention matrix
would also incur quadratic memory. Efficient kernels can avoid that
materialization, but other activations and intermediates can still dominate the
peak. Increasing the CP degree reduces some per-rank tensors, not necessarily
all of them.

The right partition depends on the sequence each module's correct computation
relies on. Causal softmax
attention requires the relevant preceding keys and values; head-axis exchange or
blockwise communication can make them available. Sparse attention selects a
subset, but its selection must still respect the model's global candidate set
and causal boundaries~\cite{yuan2025nativesparseattentionhardwarealigned,%
lu2025mobamixtureblockattention}. Linear attention can instead summarize prior
shards through recurrent state, with a convolution halo where needed: the short
causal convolution in front of it has a window of $w$ tokens, so the first
positions of a shard read the last $w-1$ tokens of the preceding shard; those
tokens are the halo, supplied by the preceding rank~\cite{%
yang2025gateddeltanetworksimproving,flashlinearattentioncp}. A vision tower
operates on complete images before fusion, while a lookup module needs particular
rows and may need token context at shard boundaries. Pointwise expert computation
depends on no other token, so each rank computes it on its own shard.

Different training-data inputs also have different effects. Fixed-length and packed
variable-length inputs have different boundary and balancing requirements;
image-text inputs add image boundaries and feature ordering. A partition that is
balanced by token count alone need not balance the work of all modules. Packed
document boundaries must also be respected by attention, state updates, and
labels rather than treated as ordinary shard boundaries.

\subsection{Cross-rank dependencies and local peaks}
CP mechanisms address \emph{cross-rank} dependencies: head exchange changes the
layout, key-value gathering or blockwise exchange supplies the keys and values
of tokens on other ranks, and state or halo communication supplies the boundary
information required by a recurrence. Sparse and compressed attention may instead communicate compressed
representations or selected rows, provided selection and boundary handling
preserve the intended semantics. These mechanisms have different communication,
memory, and synchronization costs; no single choice is suitable for every
module and layout.

Separately, \emph{local} tensors may set the peak even after sequence sharding.
Examples include logits over a large vocabulary, expert dispatch buffers, visual
position interpolation intermediates, and temporary kernel workspaces. Chunking
can bound the amount materialized at once; recomputation, offload, and workspace
management offer other trade-offs. These techniques do not replace the
communication needed to satisfy a module's dependencies, nor does CP alone
remove every local peak.

\subsection{Correctness and scaling challenges}
\label{sec:archetypes}
Three things go wrong repeatedly under context parallelism. Memory stops
scaling: a tensor replicated in full on every rank takes the same space at any
CP degree. Semantics drift silently: labels shifted per shard lose cross-shard
targets, and local top-$k$ is not global top-$k$. Communication is
order-sensitive: state must be passed in rank order, and every rank must join
each collective. None of the three shows up in a loss curve, so numerical
comparison, boundary tests and profiling are needed.

\section{A Dependency Taxonomy for Modules}
\label{sec:taxonomy}

\subsection{The contract}
For each module that participates in CP we record six fields.

\begin{itemize}
  \item \emph{Dependency type}: which kind of dependence the module has on the
        rest of the sequence; Section~\ref{sec:classes} lists the six. This is
        the field that decides which schemes can be exact.
  \item \emph{Required set}: the data that must reach the module for its
        computation to be exact. For a softmax layer it is the keys and values
        of the full causal prefix, for a block-sparse layer the compressed
        blocks used for selection, and for a linear layer only the state at the
        shard boundary.
  \item \emph{Partition axis}: the axis along which the module can be divided.
        For attention it is heads or sequence; for a lookup table it is table rows.
  \item \emph{State}: what must cross a shard boundary: nothing, a recurrent
        state, or an index.
  \item \emph{Boundary}: alignment and halo requirements. Ignoring this field is
        what turns an otherwise exact scheme into a subtly wrong one.
  \item \emph{Pack rule}: how document boundaries interact with the other five
        fields.
\end{itemize}

These six fields decide which CP scheme is exact. In our implementation they
appear in three places: as the kind of a patch installed at
startup, as validation performed when the configuration is read, and as explicit
state objects threaded between layers.

\subsection{Six dependency classes}
\label{sec:classes}
The dependency-type field takes six values. \emph{Pointwise} modules interleave no
information across tokens, i.e., they do not depend on information from other
tokens (mixture-of-experts, the output head), so they constrain CP only
through their parallelism layout. \emph{Causal-global} modules
(softmax, MLA) need the full preceding sequence. \emph{Causal-state} modules
(linear attention and its gated variants) need the state accumulated by all preceding
tokens, but access it through a fixed-size interface. \emph{Block-global}
modules (block-sparse and compressed attention) need a global view of compressed
blocks in order to select. \emph{Image-local} modules need all patches of one
image and nothing outside it. \emph{Row-lookup} modules need specific rows of a
table, whose location is unrelated to the sequence position that requests them.

Two modules in the same class may still differ in \emph{boundary}. A linear
layer with a causal convolution needs a halo where a pure recurrence does not.
Their exact schemes must satisfy their respective boundary requirements; sharing a
dependency class alone does not remove those requirements.

\subsection{Which scheme is exact}
Table~\ref{tab:matrix} is the central reference. Rows are dependency classes,
columns are CP schemes, and each cell states whether the combination is exact,
inapplicable, or local execution. Pointwise modules execute
locally on sequence shards and need no sequence-communication scheme, subject to
their own parallelism layout, such as expert parallelism (EP). Image-local
modules are exact under head exchange and sequence gather as well, but the
scheme we adopt partitions by image, because the vision tower's partition axis
is the image rather than the sequence (Section~\ref{sec:vision}).

Two entries account for most of the argument. Causal-state admits three
exact schemes: state passing~\cite{sun2024lasp,sun2025lasp2}, head exchange, and
sequence gather (Section~\ref{sec:linear}). We use the first two; choosing
between them is a cost decision, not a correctness one, and that is the clearest
illustration of why CP should be decided per module. Block-global is exact under sequence-axis gather,
sparse collection, and head-axis exchange alike, provided the indexer scores the
complete candidate set in global coordinates; an indexer that scores only its
own shard is approximate under all three. The three differ in cost: after
head-axis exchange every rank holds all query rows, so the indexer scores the
whole sequence against the whole sequence, and the exchange moves all of Q, K
and V however few tokens are selected.

Abbreviations in the module examples: MoE (mixture-of-experts), MLA (multi-head latent attention), GDN (Gated DeltaNet), KDA (Kimi
Delta Attention), DSA (DeepSeek Sparse Attention), CSA2 (Compressed Sparse
Attention 2), QSA (Qwen Sparse Attention), and PLE (per-layer embedding).

% Table 1: six dependency classes x five CP schemes.
\begin{table}[t]
\centering
\caption{Dependency classes vs.\ CP schemes. \textbf{E}~= exact up to
floating-point reassociation, \textbf{X}~= not an applicable scheme, and
\textbf{L}~= local execution on sequence shards; no sequence communication is
needed for pointwise computation. Exactness is
conditional on the module's layout and boundary requirements. For block-global
modules, E requires that the indexer score the complete candidate set in global
coordinates; an indexer that scores only its own shard is approximate under
every scheme.}
\label{tab:matrix}
\small
\resizebox{\textwidth}{!}{%
\begin{tabular}{@{}llccccc@{}}
\toprule
Dependency class & Module examples & Head exch.\ (Ulysses) & Seq.\ gather (KV-AG) & State passing & Sparse collect & Row shard \\
\midrule
pointwise        & MoE                    & L & L & L & L & L \\
causal-global    & softmax, MLA            & E & E & X & X & X \\
causal-state     & GDN, KDA                & E & E & E & X & X \\
block-global     & DSA, CSA2, QSA          & E & E & X & E & X \\
image-local      & vision tower            & E & E & X & X & X \\
row-lookup       & Engram, PLE            & X & X & X & E & E \\
\bottomrule
\end{tabular}%
}
\end{table}

\subsection{What existing systems can express}
Table~\ref{tab:capability} summarizes capabilities documented for representative
systems. Related
multimodal systems use different mechanisms: a frozen tower can be isolated in
its own pipeline stage~\cite{jang2026efficientdistributedmllmtraining}, sequences
can be placed across devices~\cite{xiang2026zelligemoldablesequenceplacement}, and
communicators can be divided across module types~\cite{%
karnati2026heterogeneousparallelismmultimodallarge}.

% Table 1b: documented capabilities; unmarked cells are not negative claims.
\begin{table}[t]
\centering
\caption{Selected documented capabilities. A check mark identifies coverage
reported by the cited work or claimed by our implementation.}
\label{tab:capability}
\small
\begin{tabular}{@{}lcccccc@{}}
\toprule
System & global & block-sparse & causal-state & vision & row-lookup & multi-semantics \\
      & attn.  & attn.        & (linear attn) & tower  & (tables)   & in one step \\
\midrule
Megatron-CP (ring)~\cite{megatroncp} & \checkmark & -- & -- & -- & -- & -- \\
USP~\cite{fang2024uspunifiedsequenceparallelism} & \checkmark & -- & -- & -- & -- & -- \\
FCP~\cite{zhao2026unleashingscalablecontextparallelism} & \checkmark & -- & -- & -- & -- & -- \\
HyScale~\cite{deng2026hyscalescalinglongcontexttraining} & -- & \checkmark & -- & -- & -- & -- \\
FLA \texttt{cp\_context}~\cite{flashlinearattentioncp} & -- & -- & \checkmark & -- & -- & -- \\
FlashQLA~\cite{lin2026flashqlaefficientcontextparallelism} & -- & -- & \checkmark & -- & -- & -- \\
\textbf{Ours}    & \checkmark & \checkmark & \checkmark & \checkmark & \checkmark & \checkmark \\
\bottomrule
\end{tabular}
\end{table}

\subsection{Cost model and selection}
Given a contract and a topology, selection is a constrained minimization of
communication time, computation and peak memory, subject to the \emph{boundary}
and \emph{pack rule} fields of the contract and to the divisibility conditions
of the topology:
\begin{equation}
  \min \; \alpha \frac{\mathrm{comm}}{\mathrm{BW}} + \beta \,\mathrm{flops}
        + \gamma \,\mathrm{peak\_mem}
  \qquad \text{s.t.} \quad
  \text{boundary},\; \text{pack rule},\; \text{divisibility},
\end{equation}
where $\alpha$, $\beta$ and $\gamma$ weight the three terms. In practice the
decision reduces to a short list of rules.
Linear attention takes state passing when shards are long and the head
count is small, and head exchange when the head count is divisible by the CP
degree and ordered prefix composition is too costly. Full attention takes head exchange when the head count is divisible by the degree,
and sequence-axis gather when keys and values are compressed into a latent shared
by all heads (MLA) or reused across layers. Block-sparse attention takes sparse
collection whenever the number of
selected tokens is much smaller than the sequence; head exchange stays exact
but scores the whole sequence on every rank and moves all of Q, K and V.
Lookup tables are sharded by row. Section~\ref{sec:composition} adds the
conditions that must hold when these choices differ from layer to layer, as
they normally do.
\section{Design Overview}
\label{sec:overview}

\begin{figure}[t]
  \centering
  \includegraphics[width=\linewidth]{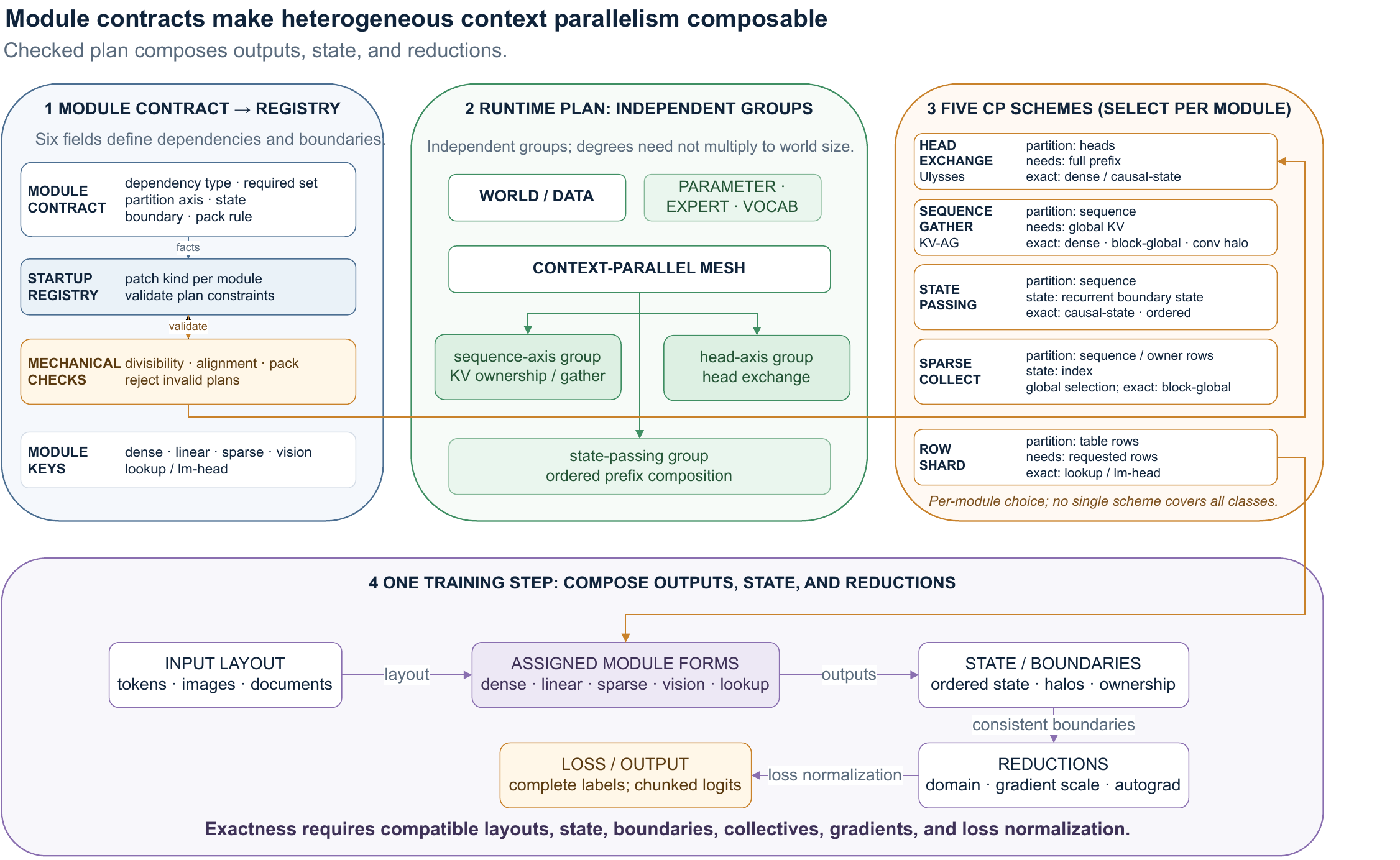}
  \caption{Design overview: a contract records the data each module needs for
  correct computation; the runtime plan assigns each module a CP scheme and a
  communication group; a training step composes the modules' outputs, state, and
  reductions.}
  \label{fig:overview}
\end{figure}

Our runtime is organized around the part of the sequence each module needs for
correct computation. Three parts work together (Figure~\ref{fig:overview}): a
contract records what each module needs; a runtime plan assigns each module a CP
scheme that satisfies its contract; and a training step composes the schemes of
all modules while preserving the model's semantics.

\paragraph{Module contract.} The contract in Section~\ref{sec:taxonomy}
records a module's dependency type, required set, partition axis, state,
boundary, and packing rule. These fields identify which parallel schemes can satisfy the
module's requirements. The execution plan is selected for the model and
configuration, then checked against the applicable layout and boundary
constraints.

\paragraph{Runtime plan.} The runtime hosts multiple schemes within a model rather
than imposing one communication pattern on every module. Sequence- and head-axis
partitioning, recurrent-state exchange, sparse collection, image-level sharding,
and row-level table placement serve different dependencies. Their process groups
and degrees depend on the implementation and model configuration; when adjacent
modules use different schemes, their layouts and ownership must remain compatible.
The plan also distinguishes cross-rank dependencies from rank-local execution:
chunking or offload can bound local working sets without defining a new CP scheme.

\paragraph{Composition in a training step.} Each module consumes its required
inputs and produces outputs in the layout expected by the next module. State,
sequence positions, document and image boundaries, collective participation,
and gradient and loss reductions must remain consistent across the step. The
conditions in Section~\ref{sec:composition} make these requirements explicit:
exactness of each module's scheme in isolation does not imply exactness of the step.

Consider a hybrid training step. A linear-attention layer propagates recurrent
state and exchanges convolution halos across sequence shards. A sparse layer
uses global-coordinate selection and collects the required rows from other ranks,
while a full-attention layer can exchange heads. For multimodal input, the vision tower can
assign complete images to ranks and restore their features in order before
fusion. The output head can compute loss in token chunks to limit local logits.
The CP choices address what each module's correct computation needs from other
ranks; chunking addresses how much is materialized locally. Their composition must preserve the boundaries,
ordering, gradients, and loss normalization of the original computation.

\section{Exact CP Schemes per Module Class}
\label{sec:modules}

This section states, for each dependency class, the scheme we use, why it is
exact, and when it should not be used. By exact we mean equivalence to
computing on the whole sequence: splitting it changes nothing but the order of
floating-point summation.

\subsection{Causal-global: softmax attention and MLA}
\label{sec:global}
The natural scheme is head-axis exchange: a rank holds a slice of the sequence and,
after the exchange, complete sequences for a subset of heads. Exactness is
immediate because every head's computation has all tokens available, so the
attention computed is the attention a single device would compute; the only
difference is the order in which the per-key terms are summed. Floating-point
addition is not associative, so the results can differ in the last bits, and
that is the difference we allow.

The difficulty is not the exchange. It is causality at scale. Materializing a
dense causal mask costs $\bigO(S^2)$, about 1.8\,TiB at one million
tokens in bf16, so the mask must never exist. We rely on kernels that express
causality natively. On the Ascend NPUs we target, the fused attention
operator takes a built-in causal mode in which the supplied mask is a constant
placeholder whose contents the kernel ignores; the placeholder is a fixed
2048$\times$2048 boolean tensor, so mask cost is a few megabytes regardless of
$S$, and it is allocated once and reused. The reference implementation keeps the
same \emph{bottom-right} alignment, where a query block attends to a key prefix at
least as long as itself. This alignment is the easiest thing in the section to get wrong. A top-left
alignment trains and converges, and it is silently a different model; the error
surfaces only when the attention pattern is compared directly.

When the head count does not divide the CP degree there are two options. Padding
heads is exact, since the extra heads carry no parameters and produce outputs
that are discarded; we use it for head counts such as 24 at degree 16. The
alternative is to change the scheme: gather along the sequence axis instead of
splitting heads. MLA-based models take this path because their keys and values are
expanded from one low-rank latent shared by all heads, so there is nothing to
split along the head axis.

\subsection{Causal-state: linear attention}
\label{sec:linear}
This class has three exact schemes; we use two of them, and the choice between
those two is the clearest case in the paper for deciding CP per module rather
than per model. The form applies to any linear recurrence whose state update is
affine in the state; we implement and evaluate it on the delta-rule variants
that current models use.

\paragraph{Path A: state passing (adopted).}
Following the state-passing form of LASP and
LASP-2~\cite{sun2024lasp,sun2025lasp2}, as implemented by
KCP~\cite{flashlinearattentioncp}, each shard is folded into an affine
transition $(S_{\mathrm{ext}}, M)$, where $S_{\mathrm{ext}}$ is the state
accumulated from a zero initial state and $M$ captures how the shard transforms an
incoming state. One all-gather collects these pairs from all ranks, and each rank
recovers its initial state by composing the contributions of preceding ranks in
rank order; the backward pass mirrors this with the transposed transition and a
reverse-order composition. Communication is $\bigO(1)$ in the sequence length and
the transition pair is $\bigO(d_k d_v)$ per head, independent of shard length.
Four adjustments are needed for this scheme to work inside a mixed model:

\begin{itemize}
  \item We host state passing on the same CP group that the full-attention layers use,
        whether for KV-AllGather or for a head-axis exchange, avoiding a
        separate sequence reconstruction for linear layers.
  \item We hold merged initial states on a per-layer stack, because this state
        collides with two mechanisms we use elsewhere. Activation recomputation
        re-runs the forward inside the backward, and that re-run needs the same
        merged state; recomputing it would repeat the cross-rank exchange, so we
        restore it from a stash instead. Slicing the batch into micro-batches inside the
        decoder stack then sends several micro-batches through a layer before any
        backward runs, so one slot per layer would pair a micro-batch with
        another's state. The stack pops in reverse order of insertion, matching
        the order the backward unwinds. A mispaired state raises no fault: the
        gradient starts from the wrong state and the only symptom is a slightly
        worse loss.
  \item We exchange the convolution tail across ranks with a symmetric
        all-gather whose backward is a reduce-scatter. For the GDN causal
        Conv1d with width $w=4$, each shard needs the three preceding tokens;
        assuming shards contain at least three tokens, it takes them from the
        preceding rank's gathered tail. The first rank uses the convolution's
        left padding. We prepend this halo before convolution and discard the
        halo outputs, retaining only outputs for local tokens. Packed document
        boundaries also require padding or resetting the halo at each start.
  \item We compose sequentially rather than in a tree, for the reason recorded as
        CC1 in Section~\ref{sec:composition}; that section states the full set of
        composition conditions.
\end{itemize}

\begin{figure}[t]
  \centering
  \includegraphics[width=\linewidth]{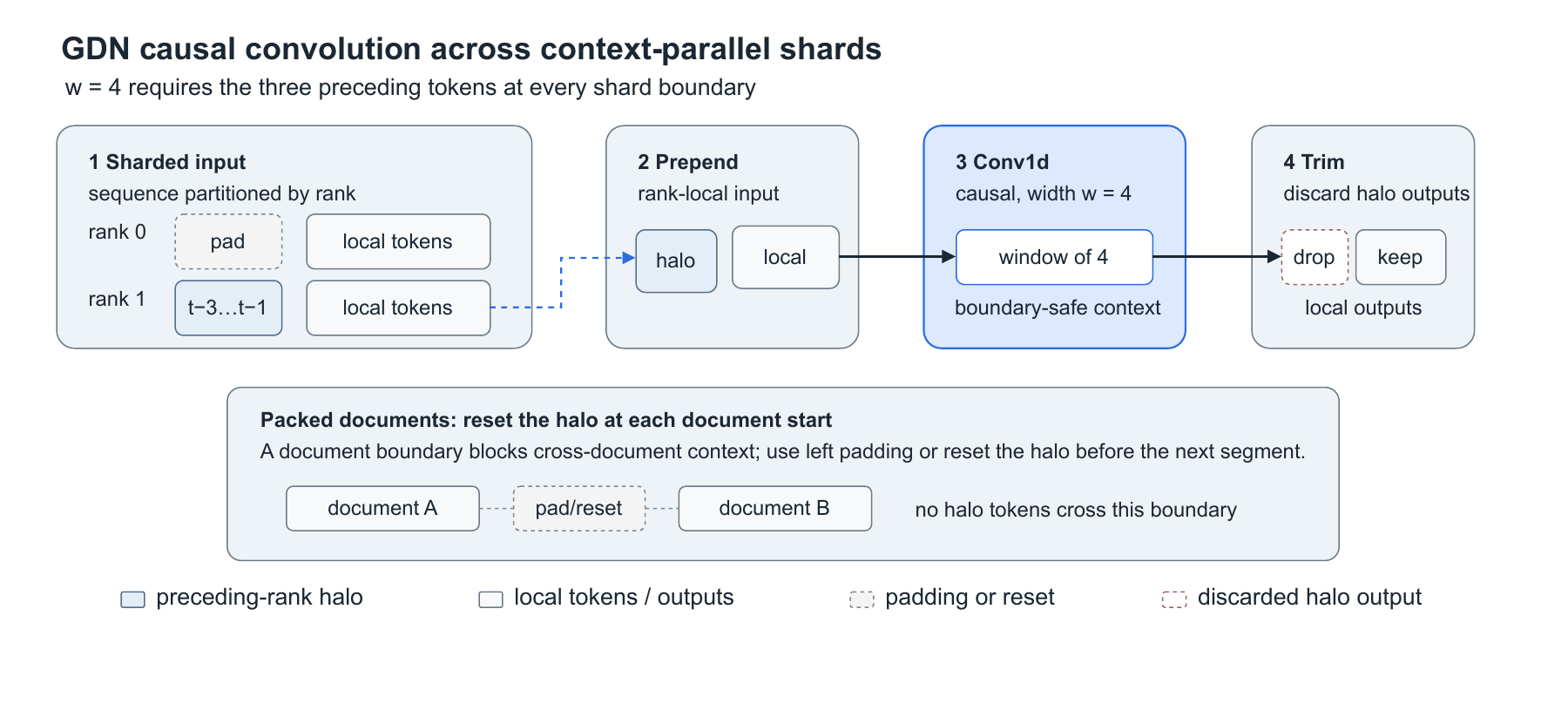}
  \caption{GDN causal convolution across context-parallel shards. For $w=4$, each shard receives the three preceding tokens as a halo; rank 0 uses left padding, the halo is prepended before the causal convolution, and halo outputs are discarded while local outputs are retained. Packed document boundaries reset or pad the halo.}
  \label{fig:gdn-conv-halo}
\end{figure}

\begin{figure}[t]
  \centering
  \includegraphics[width=\linewidth]{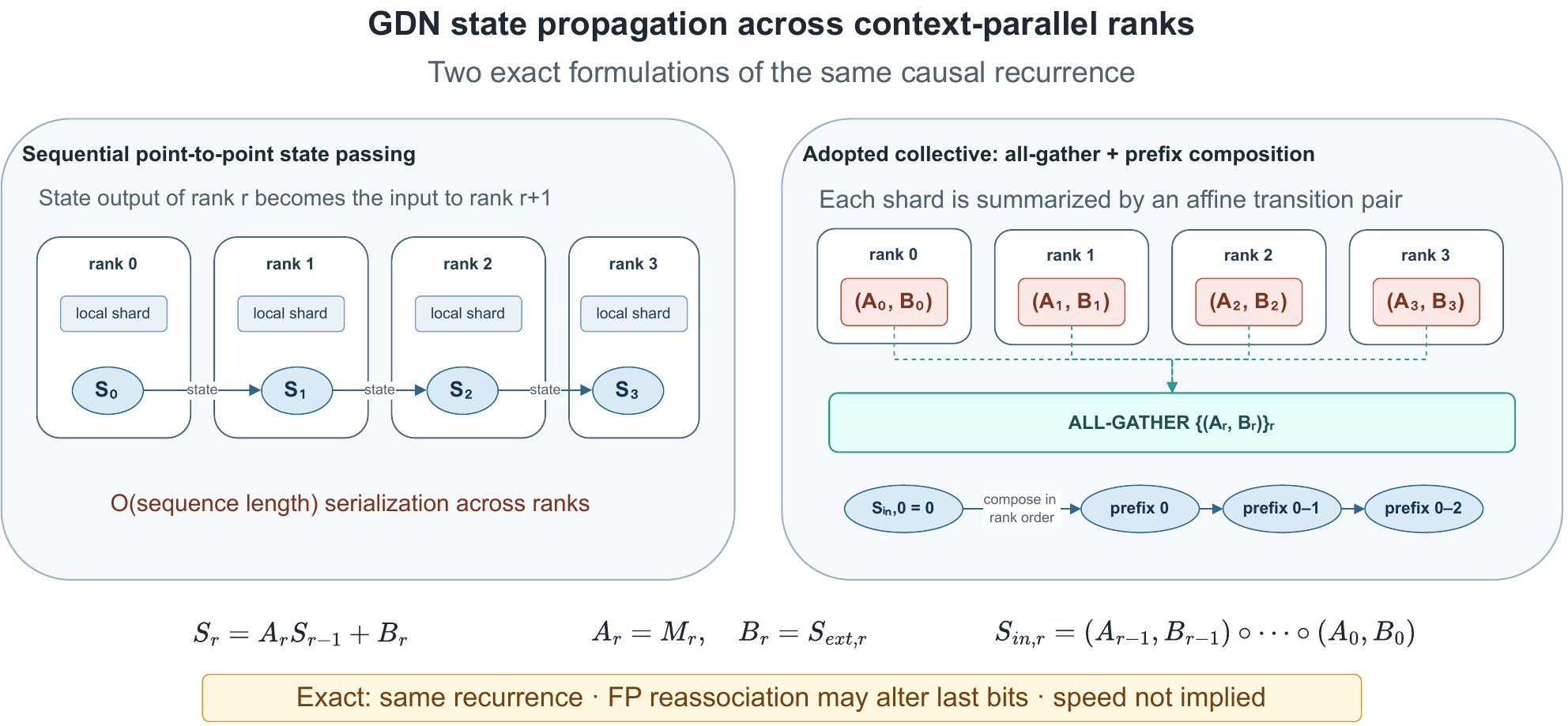}
  \caption{GDN state propagation: contrast sequential point-to-point state
  passing with all-gathered affine transitions and rank-ordered prefix composition.}
  \label{fig:gdn-state-prefix}
\end{figure}

For a rank $r$, write the state at the end of its shard as
$S_r=A_r S_{r-1}+B_r$, where $S_{r-1}$ is the state entering the shard,
$A_r=M_r$ is how the shard transforms an incoming state, and
$B_r=S_{\mathrm{ext},r}$ is the state the shard produces from a zero initial
state. Rank $r$ therefore needs only $S_{r-1}$. There are two ways to get it. A
point-to-point chain passes $S_0$ from rank 0 to rank 1, then $S_1$ to rank 2,
and so on, so each rank waits for its predecessor. The adopted alternative has
every rank compute its own pair $(A_r,B_r)$ first, all-gathers the pairs, and
then each rank composes the preceding pairs in rank order to obtain $S_{r-1}$
itself, without waiting for another rank's computation. In exact arithmetic both
compute the same recurrence; in floating point the two orders of composition can
differ in the last bits. Their communication and synchronization costs differ.
Figures~\ref{fig:gdn-conv-halo} and~\ref{fig:gdn-state-prefix} illustrate the
boundary and state mechanisms.

\paragraph{Path B: head exchange.}
A linear-attention recursion is independent per head: head $h$ updates its own
state using only its own keys and values. If the sequence axis is exchanged for the
head axis, so that each rank owns complete sequences for a subset of heads, then
the recursion is reproduced exactly and no state ever crosses a rank.
Models such as GDN place a short causal convolution before the recursion, whose
window would normally require a halo from the preceding rank. It does not,
because the convolution is depthwise: its weights can be sliced by output
channel, so a rank that owns a head subset can run the convolution over the
complete sequence using exactly the corresponding weight slice, and obtain the
same result it would obtain locally with a correct halo. This yields an exact
scheme with \emph{zero} serialization: there is no ordering constraint between
ranks and the scheme is managed by the same patch mechanism as full attention.

\paragraph{Choosing between them.}
Path~A avoids the $\bigO(S)$ traffic of head exchange and can also be used when
the head count is not divisible by the CP degree. Path~B is an alternative when
the head count is divisible by the degree; it avoids rank-ordered
state composition but exchanges sequence data. Table~\ref{tab:paths} summarizes
the comparison. The relative cost depends on head count, convolution width,
shard length, and the communication implementation; any crossover must be
established by measurement. Sequence gather is exact as well, but it
reconstructs the whole sequence of hidden states on every rank for every linear
layer, more than Path~A's fixed-size exchange and comparable to Path~B's, so
we do not use it.

% Table 2: the two schemes we use for causal-state (linear attention) modules.
\begin{table}[t]
\centering
\caption{The two schemes we use for causal-state modules. Both are exact with respect
to computing on the whole sequence; they differ in what they cost and what they
require. Path A uses the adopted all-gather, not the alternative point-to-point
state chain.}
\label{tab:paths}
\small
\begin{tabular}{@{}p{0.20\textwidth}p{0.34\textwidth}p{0.34\textwidth}@{}}
\toprule
Property & Path A: state passing & Path B: head exchange \\
\midrule
Communication volume & One all-gather of fixed-size transition pairs per layer; independent of $S$ at fixed CP degree & $\bigO(SH/\cpm)$ per exchange; head count must be divisible by the degree \\
Peak memory & gathered transition pairs plus shard-local activations & complete-sequence activations for a head subset \\
Parallelism & collective exchange followed by ordered local prefix composition; no rank-to-rank serial state chain & no ordering constraint between ranks \\
Pack support & requires document resets in state and convolution halos & requires document-aware boundaries and resets \\
Implementation surface & needs a CP-aware kernel signature & reuses the same patch mechanism as full attention \\
\bottomrule
\end{tabular}
\end{table}

\subsection{Block-global: sparse and compressed attention}
\label{sec:sparse}

\paragraph{The global-index constraint.}
Sparse attention selects a set of tokens for each query. Under CP, a rank that
scores only the tokens on its own shard selects a different set than the model
would on a single device: the top-$k$ of one shard is not part of the global
top-$k$. Selection must therefore be computed over the complete candidate set,
in global coordinates. This is what separates block-global from causal-global
modules, and it is a constraint on where the indexer runs, not on the exchange
that carries the attention. Head-axis exchange satisfies it too: after the
exchange each rank holds the full sequence for a subset of heads, so an indexer
run there scores the complete candidate set and the selection is global. We
avoid that layout for cost rather than for exactness: each rank then needs the
selection for all query rows, so the indexer scores the whole sequence against
the whole sequence, and the exchange moves all of Q, K and V however few tokens
are finally selected.

\paragraph{Two ways to keep the selection global.}
The direct way is to gather the indexer inputs and run the indexer
redundantly on every rank over the complete sequence. Because every rank applies
the same function to the same inputs, the resulting selection is identical by
construction, a stronger guarantee than a numerical tolerance. The selection is
discrete and carries no gradient into attention, and the indexer is cheap
relative to attention, so the redundancy is affordable. When several layers
share one selection, the layer that computes it
passes it to the layers that reuse it, and a reusing layer rejects it if it
covers only one shard rather than the full sequence.

The second way localizes the indexer: the query side stays on each rank's own
shard, and keeping the selection global costs a gather of the compressed keys
across ranks. The query-side projections are per-token linear maps, so a rank
can compute the rows belonging to its own shard; the indexer then scores a prefix
in end-aligned coordinates, matching the convention of the sparse attention
operator, so the selected indices can be passed to the operator as they are.

On the key side, each rank projects and compresses only its own tokens, which
leaves exactly one cross-rank dependency: the compressor carries the previous
window's key and gate slices, so a shard's first window needs the last window's
slices from the preceding rank (rank 0 uses the stateless initial window). We
resolve that with a small boundary exchange of a few kilobytes, after which only
the compressed entries are gathered; since compressed entries are shorter than
hidden states by the compression ratio, the gathered volume falls by the same
factor. When the local length is not divisible by the compression ratio, a window
straddles the shard boundary instead, and the implementation all-gathers the
hidden states and compresses the sequence prefix up to the end of this rank's
segment. The result is the same, but the fallback gathers hidden states rather
than compressed entries, so the saving of this step disappears. With the
splitter of Section~\ref{sec:pack}, which cuts at multiples of the compression
ratios, this fallback never triggers.

\paragraph{Sparse collection.}
Once the selection is global, a rank still needs the rows it selected that other
ranks own. We fetch them with variable-length all-to-alls: first the counts,
that is, how many rows each rank wants from each other rank; then the local row
offsets of the requested rows, so that the owner can index-select them; and
finally the rows themselves. The requests are the sorted, deduplicated union of
the selections of this rank's queries, sorted by global position before the
exchange. Because shards are contiguous ranges of the sequence, the sorted
requests are already grouped by owner: all rows from rank 0, then all from
rank 1, and so on. Concatenating the received blocks in rank order therefore
reproduces the request order, with no permutation. The backward pass is the transpose of this exchange: each requested
row's gradient goes back to the rank that owns it, and rows requested more than
once have their gradients summed. Communication is proportional to the number of
selected rows, not to the sequence length, and that is what makes the scheme
viable at one million tokens.

\paragraph{Bounding score workspace.}
Even when only a sparse set is finally selected, the indexer first computes a
score for every query--candidate pair, and that dense score matrix can dominate
peak memory. Scoring a fixed-size chunk of queries at a time, and keeping only
the selection needed downstream, bounds this temporary at $Q_c\times S/c$ entries,
one chunk of $Q_c$ queries against all $S/c$ candidates, rather than
$S_q\times S/c$ for the full local query length $S_q$. Chunking must not change the result: each
chunk considers the same eligible global candidates, causal and document masks,
and tie-breaking rule as the unchunked indexer. Chunking the candidates instead
would also require a correct merge of the per-chunk top-$k$ into a global
top-$k$.

\paragraph{Determinism.}
When two candidate tokens score equally, selection must be resolved by global
position rather than by an unstable sort over shard-local indices. Otherwise
different CP topologies select different token sets for identical inputs, the loss
drifts in a way that is very hard to attribute, and cross-topology equivalence
tests fail for a reason that looks like a numerical bug.

\paragraph{Fused operators.}
At this length a fused operator is a memory optimization, not only a speed one:
it takes the selection as indices and masks internally, so the representation an
unfused path would need is never built. An auxiliary bias over compressed blocks
is the clearest case --- the fused sparse-flash kernel takes the top-$k$ indices
directly, and the bias, which only the eager path reads, costs
$2S\cdot S/4$ bytes at compression ratio 4 in bf16: about 34\,GB at 256K
tokens on a single device, and $34/K$ GB per rank at CP degree $K$.

\subsection{Image-local: the vision tower}
\label{sec:vision}
The vision tower processes each image in full and has no causal structure, so its
partition axis is the image rather than the sequence. We assign images to ranks so
that each encodes roughly $1/K$ of the visual tokens, then gather the features
back in the original image order before text fusion. Exactness requires a
compensation in the backward pass: the gather replicates features across ranks, so
each rank's contribution to the gradient must be multiplied by the number of ranks
that received it. Omitting that scaling trains without error and with slightly
wrong vision gradients.

The fusion point imposes an ordering invariant that is easy to violate. Image
features must be restored to their positions in the sequence before the sequence
is sharded, and that order must survive the gather; an implementation that
reorders images for balance and forgets to invert the permutation produces a model
that attends to the wrong picture without ever crashing.

\subsection{Row-lookup: conditional memory and n-gram tables}
\label{sec:lookup}
Lookup tables are not sharded by sequence. We shard them by row across the
vocabulary-parallel group, so that each rank owns a contiguous range of rows and a
lookup becomes a cross-rank row request whose cost is proportional to the number
of rows touched, not to the sequence length.

Both table families are n-gram tables: the conditional-memory table and the
per-layer tables hash a token with its predecessors, so the correct n-gram of a
token at a shard boundary depends on up to $n-1$ preceding tokens, where $n$ is
the n-gram order; those tokens live on the preceding rank. Rather than gather
the complete sequence, we send only those $n-1$ tokens with a variable-length
all-to-all and fill the first rank's left halo with the padding identifier the
hash function already uses at sequence starts. The result is bitwise equivalent to
hashing the complete sequence and then slicing, because every window is
reconstructed exactly; the exchanged payload is $n-1$ token identifiers per
boundary, independent of both the CP degree and the sequence length.

Large tables also force a memory decision that is orthogonal to CP. For
conditional memory we keep the authoritative shard and the optimizer moments in
host memory and update only the rows touched in a step, so that a sparse update
never touches the whole table; a dense update over a table of that size would be
both slower and, in practice, impossible. For per-layer n-gram tables we either
shard the vocabulary dimension and route lookups, or fall back to a frozen
host-resident table. In both cases the table is excluded from parameter
sharding, since splitting it twice is wasteful and incorrect.

\subsection{Token-local routing: chunked MoE}
\label{sec:chunk-moe}
Expert dispatch can materialize routing, permutation, and expert-input buffers
for all local tokens at once. Processing token chunks through routing, dispatch,
expert computation, and combination can reduce the size of these transient
buffers; the chunk size trades peak workspace against launch and communication
overhead. This does not by itself bound saved activations, expert parameters, or
the peak of other modules, and backward or recomputation must preserve the
routing decisions and accumulate expert and router gradients across chunks.

Chunking must not change the model: the token-to-expert assignments, the routing
weights and the output order must be the same as in an unchunked MoE. This is
not automatic. An expert capacity limit caps how many tokens an expert accepts,
and tokens beyond the cap are dropped; both depend on how many tokens the whole
batch sends to each expert. If three tokens reach an expert with capacity two
and fall into two chunks as two and one, the unchunked batch drops one, whereas
each chunk sees at most two and drops none. A load-balancing loss is computed from the share of the
batch's tokens routed to each expert, and stochastic routing makes random
choices that differ per chunk. Applying any of these per chunk in isolation
changes the model. Such configurations need routing decisions for the whole
batch and correctly aggregated statistics; otherwise chunking must be turned
off.

\subsection{Loss and head semantics}
\label{sec:loss}
The output head has the same vocabulary-sized dimension as a lookup table:
logits are $\bigO(SV)$, and at one million tokens with a vocabulary of
$1.6 \times 10^5$ the intermediate tensors alone are far beyond device memory.

Two things are required. First, labels must be shifted on the complete sequence
and only then sharded. Next-token prediction pairs position $t$ with the label at
$t+1$, so the target of the last position of a shard is the first token of the
next shard. With labels $[a,b,c,d]$ split into $[a,b]$ and $[c,d]$, shifting on
the complete sequence yields $a\to b$, $b\to c$ and $c\to d$, whereas shifting
within each shard yields only $a\to b$ and $c\to d$: the pair $b\to c$ is lost.
One such sample disappears at every shard boundary, so the larger the CP degree,
the more training signal is dropped. Our loss helper therefore takes the complete
labels, shifts them on the whole stream, and hands each rank its own slice.

Second, the head must be applied in chunks. We install a chunked loss
(\texttt{chunkloss}) on the head module: for each chunk of tokens it projects that
chunk to logits, computes the cross-entropy sum for the chunk, and accumulates the
weight gradient in place, so only one $\mathrm{chunk}\times V$ block of logits
exists at a time. The per-chunk sums are added across the CP group and divided by
the global count of valid targets. A rank's share of valid targets depends on
padding, ignored positions and how the sequence was cut, so normalizing by the
local count would make the loss change with the CP degree: with eight valid
targets split three and five, the mean of the two local means is not the mean
over all eight. Dividing by the global count reproduces the loss of the
unpartitioned sequence.
\section{Composing Multiple Semantics}
\label{sec:composition}

A training step runs several CP schemes at once. Each is exact on its own, but
together they can be wrong in ways that raise no error and show no slowdown.
The seven conditions below are the ones we found, grouped by what goes wrong.
Many of them are properties of the whole training graph rather than of one
tensor, so a unit test on a single operator does not catch them.

\paragraph{CC1 (State): the boundary and order of the state chain.} The recurrent
state a layer starts from must be chained from the ranks that really precede it,
in rank order: the transition is not commutative, so a different order is a
different computation. The boundaries of the chain come from the CP group that
layer actually uses. An order-preserving tree is valid in exact arithmetic, but
our tree implementation accumulated rounding error until the backward pass
produced infinities at 256K tokens; rank-ordered composition avoided that. With
wrong boundaries a rank reads state that was never initialized (NaN from the
first step), or the chain picks up a transition that belongs to another sample.

\paragraph{CC2 (State): the layout of head-and-sequence tensors.} A tensor that
carries both a head axis and a sequence axis, such as the gate of a
linear-attention layer, must have its layout declared rather than inferred from
its shape. The gate arrives as [batch, segment length, heads]; a test that reads
the last axis as the sequence misreads it when the head count equals the
per-rank segment length, which happens in small tests. The tensor is then
transposed and time is cut along the head axis, so the decay is taken across
heads and the result is wrong.

\paragraph{CC3 (Collectives): which ranks the gradient is summed over.} The
gradient must be summed over every rank that holds different tokens, CP ranks
included. A formula written for data parallelism alone gives a zero denominator
as soon as CP is on, which breaks both the reduction size and the gradient scale.

\paragraph{CC4 (Collectives): who takes part in a collective.} Every rank must
join every collective, and the output of every collective must stay in the
autograd graph so that its backward can run. A gather whose output only some
ranks use leaves the others with a dead node: its backward never runs, the
remaining ranks hang at the next collective, and every rank shows the same call
stack.

\paragraph{CC5 (Boundaries and lifetime): boundary metadata.} Document resets,
compression blocks and convolution halos must all survive a shard boundary, and
the metadata that describes them must have the shape the kernel expects. One
assertion catches that class: a two-dimensional \texttt{cu\_seqlens} given to a
kernel that expects one dimension launches an empty grid and fails at runtime.

\paragraph{CC6 (Boundaries and lifetime): a shard is a copy, not a view.} A shard
must be copied out of its parent tensor. With batch size one a slice counts as
contiguous, so \texttt{.contiguous()} copies nothing and the view keeps the
parent buffer alive, 10--15\,GiB at one million tokens.

\paragraph{CC7 (Boundaries and lifetime): recomputation.} A layer that reuses
another layer's runtime state must not be recomputed, because a later layer may
already have overwritten it. Recomputation replays the forward and needs the
state as it was, but reads the overwritten value. We reject that combination
when the configuration is read.

\paragraph{Why this is the hard part.} Existing systems settle on one of two
compromises: one CP degree for the whole model, which is correct by construction
because nothing is composed but costs every module that disagrees; or a single
module family, which is correct because composition never happens but leaves the
heterogeneous model unsupported. These conditions are what make a third option
possible.

\section{Packing and Document Boundaries}
\label{sec:pack}

Real training batches are packed: many documents concatenated into one token
stream. Packing is not a corner case for CP. It changes the semantics of every
boundary in the contract. If only the data loader knows where documents start and
end, attention, recurrent state and the loss cross document boundaries. During
training, the sequences the model sees carry this cross-document information.

\paragraph{One document boundary list.} Every boundary decision derives from a single
list of document boundaries: linear-attention state is reset at document starts,
a convolution halo may not reach across a document, a compression block may not
mix documents, n-gram lookback stops at the document start, position encodings
are recomputed for each document, and the loss is shifted per document with
crossing targets masked. Maintaining separate notions of
where a document starts, in the attention kernel, in the linear layer, and in the
loss, is how the loss ends up disagreeing with the model in a way that no single
component's tests can see.

\paragraph{Splitting without padding.} We cut the stream into segments whose lengths
are multiples of the least common multiple of the compression ratios in use, and
we do not pad them. Segment lengths therefore differ, and a document may continue
on the next rank. A rank uses its own segment as the queries. For the keys and
values it needs, for each document its segment touches, the part of that document
that precedes its queries: nothing from other documents, and nothing from the
future. When the attention uses a finite causal window, a rank needs only the
keys that lie inside the window of at least one of its queries. How far the
prefix can be cut depends on the kernel's window size and on how it aligns the
causal mask, so both must be checked against the kernel before trimming.

\begin{figure}[t]
  \centering
  \includegraphics[width=\linewidth]{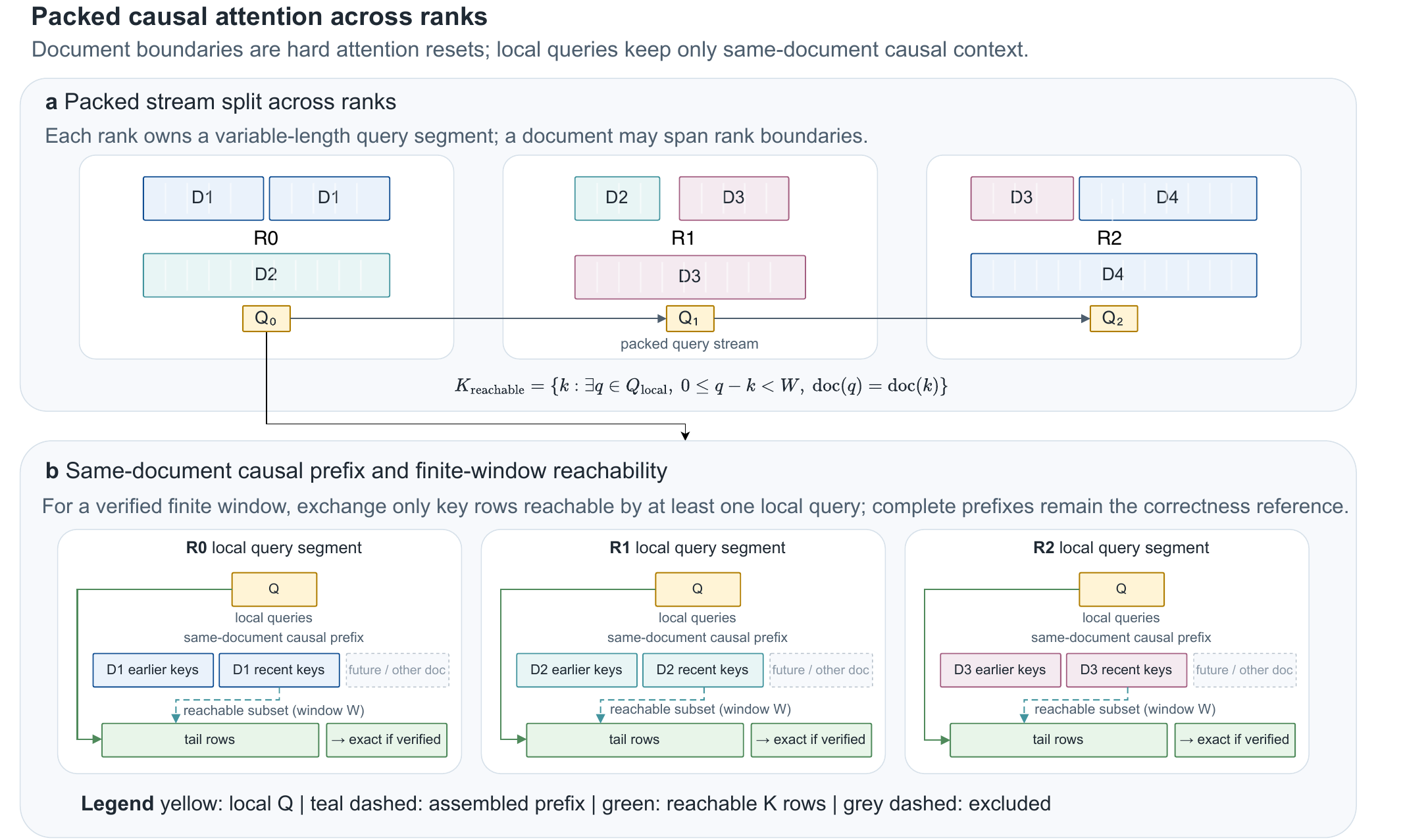}
  \caption{Packed causal attention across ranks. (a) The packed stream is split into
  variable-length query segments, one per rank, so a document may span rank
  boundaries. (b) Each rank's queries attend to the keys of the same document that
  precede them. With a verified finite window, only the key rows reachable by at
  least one local query are exchanged; the complete prefix remains the correctness
  reference.}
  \label{fig:packed-reachable-context}
\end{figure}

\begin{figure}[t]
  \centering
  \includegraphics[width=\linewidth]{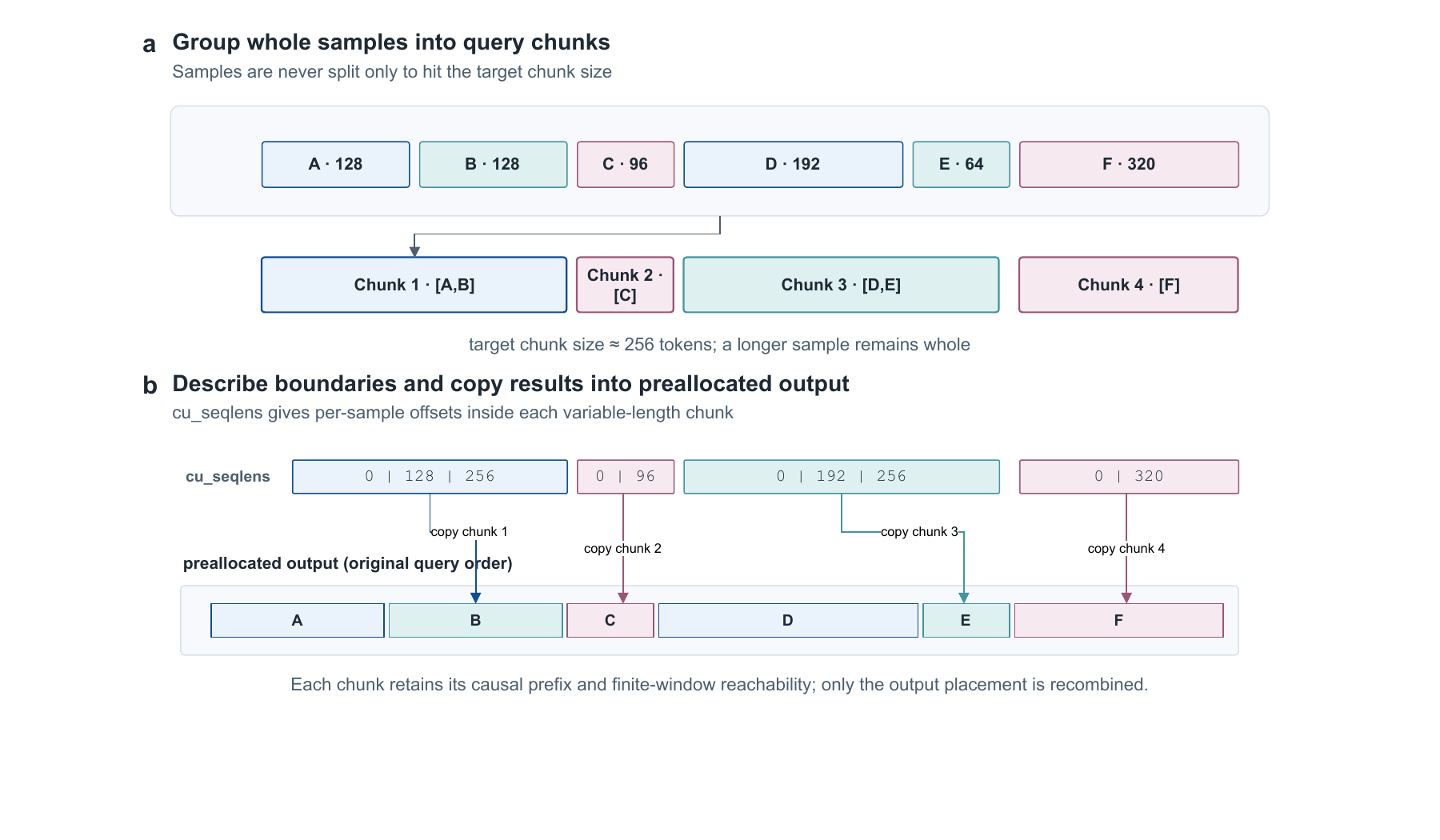}
  \caption{Packed query chunking. (a) Whole samples are grouped into query chunks; a
  sample is never split to reach the target chunk size, and a longer sample forms
  its own chunk. (b) Each chunk is described by its \texttt{cu\_seqlens} offsets, and
  its output is copied into a preallocated tensor at the original query positions.}
  \label{fig:packed-query-chunks}
\end{figure}

\paragraph{Chunked packed attention.} In the packed variable-length (packed-varlen)
path, queries are processed in chunks. Each chunk is a group of complete samples;
a sample is never split just to fill a chunk. The target chunk size is not a cap:
a sample longer than the target stays whole and forms its own chunk. Other
layouts do not use this path and stay unchunked. The variable-length attention
kernel reads \texttt{cu\_seqlens} to know where each sample's queries and
keys/values begin and end. A query chunk attends to the keys that precede it
within the same sample, limited to the window when the attention uses a finite
one, including the reachable part on preceding ranks. The output tensor is
allocated once, and each chunk is copied back to its original query positions,
rather than concatenating chunk outputs with repeated \texttt{cat}.
Figures~\ref{fig:packed-reachable-context} and~\ref{fig:packed-query-chunks}
illustrate the context and the chunk layout.

\paragraph{Loss in packed mode.} Labels are shifted on the complete stream, so a
document that spans a shard boundary keeps its targets. A target that crosses a
document boundary is masked, because it would ask the model to predict the first
token of the next document. The loss is divided by the number of valid targets in
the whole sequence. The unpadded path uses the same convention, so a loss from
one layout can be compared with a loss from the other.

\paragraph{Balance.} Work depends on document lengths and their placement as well
as the attention pattern. For one long causal document with equal contiguous
shards, the last rank has roughly twice the average attention work, and much more
than the first; this ratio does not generally hold for packed documents that
reset attention at their boundaries. Two possible remedies are complementary
chunks, pairing early and late pieces at the cost of complicating recurrent state
ordering, and a state-only pass that snapshots state at chunk boundaries before
computing chunks in a different order. Both require document-aware state resets
and a compatible schedule; their benefit and overhead must be measured rather
than assumed.
\section{Memory Optimization}
\label{sec:impl}
\label{sec:memory-optimizations}

\begin{figure}[t]
  \centering
  \includegraphics[width=\linewidth]{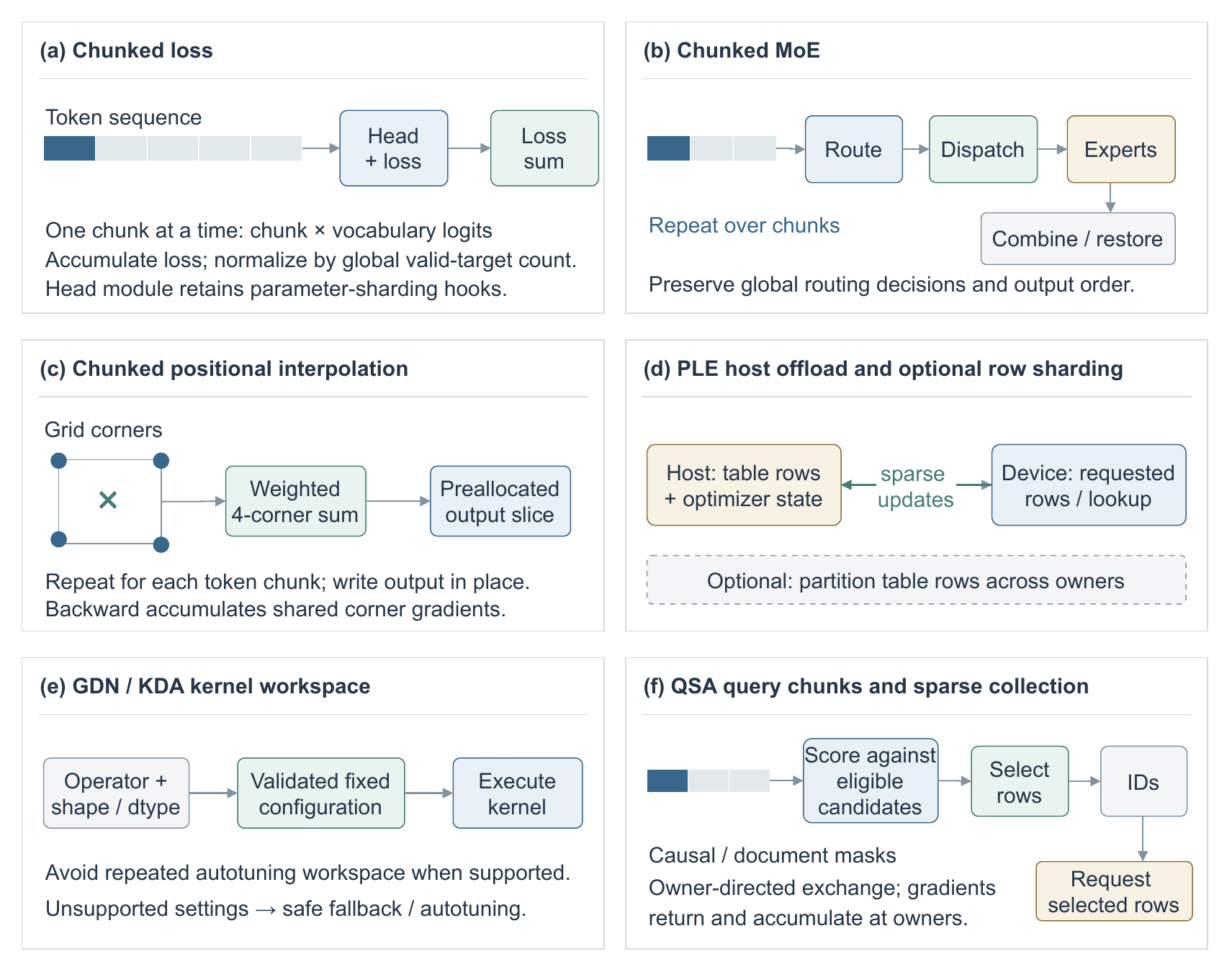}
  \caption{Mechanisms for controlling rank-local memory after context
  partitioning. The panels show chunked loss, MoE dispatch and visual positional
  interpolation, host-resident lookup with optional row sharding, restricted
  autotuning workspace, and chunked QSA scoring with sparse collection.}
  \label{fig:memory-optimizations}
\end{figure}

Context partitioning reduces the tokens assigned to a rank, but it does not
remove the vocabulary dimension of logits, a host-sized lookup table, global
key-block candidates, or operator-specific workspaces. Saved activations,
communication buffers, persistent parameters, and transient intermediates have
different lifetimes; reducing one does not necessarily reduce the peak of the
whole training step. Figure~\ref{fig:memory-optimizations} summarizes six
mechanisms that target these distinct allocations. They are selected according
to the model and configuration, not assumed to be enabled in every run.

\paragraph{Chunked loss.} A full output projection materializes logits of shape
$[S_{\mathrm{local}}, V]$, so the vocabulary dimension can leave a large
allocation even after the sequence is partitioned. We process token chunks
through the output head and accumulate their loss and gradients, limiting the
logits materialized at once to a chunk. Labels must be shifted before sequence
sharding and losses normalized by the global number of valid targets. The head
must remain under the parameter-sharding runtime so that its unshard and gradient
reduction hooks run (Section~\ref{sec:loss}). The chunk size trades temporary
memory against the overhead of repeated head invocations.

\paragraph{Chunked MoE dispatch.} Dispatching all local tokens at once can
materialize large permutation, communication, and expert-input buffers. The
chunked dispatcher processes token groups through dispatch, expert computation,
and combination, limiting the concurrent dispatch workspace.

\paragraph{Chunked visual positional interpolation.} A full four-corner
intermediate grows with the number of visual tokens and embedding width. Processing token chunks and writing into a
preallocated output avoids materializing the full intermediate at once. The
backward pass must accumulate contributions to shared corner embeddings in a
way compatible with the reference implementation. This reduces the temporary
working set in the described path, not necessarily the peak of the entire
vision tower; its actual benefit depends on chunk size and execution layout.

\paragraph{PLE host placement.} A large per-layer embedding table is indexed by
vocabulary row rather than by sequence position, so sequence partitioning does
not by itself divide the table. A host-resident path keeps the table in host
memory and transfers requested rows as needed. Row sharding across a vocabulary
parallel group is a separate, optional choice: requests are routed to row owners
and their results returned to the requester. The implementation supports a
frozen host-resident path and a row-sharded host path with sparse updates
(Section~\ref{sec:lookup}). This reduces device-resident table storage at the
cost of host memory, transfers, and potentially cross-rank communication.

\paragraph{GDN/KDA kernel workspace.} Autotuning a linear-attention kernel
benchmarks every candidate configuration, and each benchmark allocates a
workspace of its own. Once a configuration is validated for an operator, shape,
dtype and device, pinning the tuner to it skips the benchmarks and their
workspaces; turning off workspace multibuffering removes the remaining copies.

\paragraph{Chunked QSA scoring.} The sparse indexer scores every local query
against the candidate key blocks, so the score matrix stays large after query
partitioning. Scoring one budget-sized chunk of query rows at a time bounds it:
each chunk keeps only its selection and releases its scores, so the peak score
buffer is set by the chunk size, not the local query length. Selection is
unchanged, since every chunk still scores the global candidates, and only the
selected rows are then collected from other ranks.
\section{Evaluation}
\label{sec:eval}

\begingroup\setlength{\emergencystretch}{2em}\paragraph{Implementation.} The implementations are in MindSpeed-MM (Qwen3.5), MindSpeed-LLM (DeepSeek-V4-Flash), and FSDPTurbo (DeepSeek-V4.1, Qwen3.8-Flash-Next, Kimi K3, GLM-5.3-Flash, GLM-5.2).\footnote{\url{https://gitcode.com/Ascend/MindSpeed-MM}; \url{https://gitcode.com/Ascend/MindSpeed-LLM}; \url{https://gitcode.com/Ascend/FSDPTurbo}.}\par\endgroup

\paragraph{Model-specific parallel strategies.} The long-sequence runs use
parallel plans chosen for the attention and state dependencies of each model.
U denotes the Ulysses degree, KV the KV-AllGather degree, KCP the context
parallel degree used for recurrent state processing, and CP the total
context-parallel degree. A model can use different communication operations
on the same parallel group. We summarize the reported
configurations below and describe the corresponding module-level design from
Section~\ref{sec:modules}. Table~\ref{tab:model-parallel-strategies} summarizes the
module-level strategy choices. The experiments reported below all use the model
configurations of Table~\ref{tab:layer-subsets}.

\begin{table}[ht]
\centering
\small
\setlength{\tabcolsep}{3pt}
\caption{Model configurations of the 1024K runs. Layer and expert counts are
given as the number used in the run over the total of the full model.}
\label{tab:layer-subsets}
\begin{tabular}{llll}
\toprule
Model & 1024K run & Layers & Experts \\
\midrule
Qwen3.5-35B & U2 KV64 packed / U2 KV32 fixed & full & full \\
Qwen3.5-27B & U4 KV64 packed / U4 KV32 fixed & full & full \\
Qwen3.8-Flash-Next & U2 KV16 & 4 of 48 & 128 of 512 \\
Kimi K3 & KCP32 + KV-AllGather & 4 of 93 & 16 of 896 \\
GLM-5.3-Flash & KCP32 + KV-AllGather & 4 of 45 & 128 of 288 routed \\
GLM-5.2 & kv32 & 4 of 78 & all 256 routed \\
DeepSeek-V4-Flash & CP32 & 4 of 43 & 16 of 256 routed \\
\bottomrule
\end{tabular}
\end{table}

\begin{table}[ht]
\centering
\small
\setlength{\tabcolsep}{3pt}
\caption{Model-specific parallel strategies and partitioning dimensions. State
refers to communication of recurrent dependencies, rather than necessarily
partitioning the state matrix. PLE placement and row sharding depend on the
configuration.}
\label{tab:model-parallel-strategies}
\begin{tabular}{p{0.20\textwidth}p{0.20\textwidth}p{0.34\textwidth}p{0.16\textwidth}}
\toprule
Model & Module & Parallel strategy & Dimension \\
\midrule
Qwen3.5 & Full attention & Ulysses + KV-AllGather & Sequence $\times$ head \\
 & GDN linear attention & Ulysses + GDN state parallelism & Head + state \\
 & Vision tower & Image data parallelism & Per image \\
\midrule
Qwen3.8-Flash-Next & QSA sparse attention & Ulysses + KV-AllGather + sparse collection & Sequence $\times$ head \\
 & GDN linear attention & Ulysses + GDN state parallelism & Head + state \\
 & PLE lookup table & Host placement; optional row sharding & Row \\
\midrule
GLM-5.3-Flash & DSA sparse attention & KV-AllGather on KCP group & Sequence \\
 & KDA linear attention & KCP & State \\
\midrule
Kimi K3 & MLA full attention & KV-AllGather & Sequence \\
 & KDA linear attention & KCP & State \\
\midrule
GLM-5.2 & MLA + DSA & KV-AllGather, optionally with Ulysses & Sequence or sequence $\times$ head \\
DeepSeek-V4-Flash & Sparse attention + compressor & Ulysses or KV-AllGather & Head or sequence \\
DeepSeek-V4.1 & DSA & KV-AllGather & Sequence \\
 & Engram & Host-resident table, sharded by row & Row \\
\bottomrule
\end{tabular}
\end{table}

\textbf{Qwen3.5.} Full attention combines Ulysses head partitioning with
KV-AllGather over sequence partitions, allowing the plan to use both dimensions
when distributing long contexts. GDN linear attention instead combines head
partitioning with recurrent-state communication, since its cross-partition
dependency can be expressed through state rather than the full sequence of KV.
The design also supports distributing whole images across devices for the
vision tower. The 1024K runs use U2 KV64 for 35B packed,
U2 KV32 for 35B fixed, U4 KV64 for 27B packed, and U4 KV32 for 27B fixed
(Table~\ref{tab:qwen35-1024k}).

\textbf{Qwen3.8-Flash-Next.} Its QSA sparse-attention design combines Ulysses,
KV-AllGather, and sparse collection, using head and sequence partitioning while
retrieving selected rows for sparse attention. GDN uses head partitioning and
state communication to handle its recurrent dependency. These mechanisms
address different dependencies within the same model. The 1024K run uses U2 KV16 and a partial model with 4 of 48 layers and 128 of
512 experts (Table~\ref{tab:layer-subsets}).

\textbf{DeepSeek-V4-Flash.} Sparse attention and its compressor motivate
communication of compressed representations and handling of compressor
boundaries, rather than exchange of expanded KV throughout the sequence.
Table~\ref{tab:before-after} compares a KV-AllGather baseline at kv16 with KVCmp (KV compress; Section~\ref{sec:sparse}) at CP16.
Ulysses and KV-AllGather are alternative
paths in the compressor design.

\textbf{Kimi K3 and GLM-5.3-Flash.} Both models include KDA linear attention,
whose cross-partition dependency is handled through recurrent state and
convolution boundaries. Kimi K3 also contains MLA, and both module types share one CP group, on which
MLA uses KV-AllGather and KDA uses KCP; the reported
1024K run is labeled KCP32 + KV-AllGather. For GLM-5.3-Flash, DSA uses KV-AllGather on the KCP
group while KDA uses state communication on that group. Its 1024K run is
reported as KCP32 with KV-AllGather. Both runs use partial layer configurations
(Table~\ref{tab:layer-subsets}).

\textbf{GLM-5.2.} The reported 1024K cross-cabinet run uses KV32 with matrix
absorption and KV-AllGather (Table~\ref{tab:other-1024k}). For its MLA
and DSA modules, gathering compressed representations after matrix absorption
avoids communicating expanded per-head KV. Ulysses can also be combined with
KV-AllGather in the design.

\paragraph{Long-sequence validation.} Table~\ref{tab:qwen35-1024k} reports the
Qwen3.5 1024K runs, Table~\ref{tab:other-1024k} the 1024K runs of the other
models, and Table~\ref{tab:before-after} pairs each run with its baseline.
Memory in these tables is the per-rank peak of the run. All runs use FSDP, so the
model state is sharded across every rank of the run, and a run with more ranks
holds less model state per rank.

\begin{table}[t]
\centering
\small
\setlength{\tabcolsep}{3pt}
\caption{Qwen3.5 1024K runs. 35B is MoE; 27B is dense.}
\label{tab:qwen35-1024k}
\begin{tabular*}{\textwidth}{@{\extracolsep{\fill}}llrr@{}}
\toprule
Model & Format / configuration & Memory & Step (s) \\
\midrule
35B & Packed / U2 KV64, 128 dies & 30--37 GB & 176.81 \\
35B & Fixed / U2 KV32, 64 dies & 35--41 GB & 56.51 \\
27B & Packed / U4 KV64, 256 dies & 55--57 GB & 156.85 \\
27B & Fixed / U4 KV32, 128 dies & 59--60 GB & 102.02 \\
\bottomrule
\end{tabular*}
\end{table}

\begin{table}[t]
\centering
\small
\setlength{\tabcolsep}{1pt}
\caption{1024K runs of the other models. Layer and expert counts are in
Table~\ref{tab:layer-subsets}. An A3 machine has 8 NPUs and 16 dies and can be
split into 16 ranks, one per die; an A5 machine has 8 NPUs.}
\label{tab:other-1024k}
\begin{tabular*}{\textwidth}{@{\extracolsep{\fill}}llrr@{}}
\toprule
Model and scenario & Configuration & Memory & Step (s) \\
\midrule
Qwen3.8-Flash-Next, two A3 machines (32 dies) & U2 KV16 & 44 GB & 356 \\
Kimi K3, two A3 machines (32 dies) & KCP32 + KV-AllGather & 58 GB & 78 \\
GLM-5.3-Flash, two A3 machines (32 dies) & KCP32 + KV-AllGather & 50 GB & 21.4 \\
GLM-5.2, four A5 machines (32 NPUs) & kv32, matrix absorption + KV-AllGather & 45 GB & 27.5 \\
DeepSeek-V4-Flash, two A3 machines (32 dies) & KVCmp, CP32 & 47--49 G & 6.7 \\
\bottomrule
\end{tabular*}
\end{table}

\begin{table}[htbp]
\centering
\footnotesize
\setlength{\tabcolsep}{2pt}
\caption{Runs before and after optimization. A dash indicates an unreported
time. kv$N$ denotes KV-AllGather on a group of $N$; for Kimi K3 it is the same
group as KCP. The FSDP shard count is the number of dies; dies beyond the CP
degree run data-parallel replicas.}
\label{tab:before-after}
\resizebox{\textwidth}{!}{%
\begin{tabular}{lllll}
\toprule
Model: algorithm before $\rightarrow$ after & Length & FSDP shards & Memory & Step (s) \\
\midrule
Qwen3.5-35B (A3): Ulysses16 $\rightarrow$ U2 KV8 & 16K$\rightarrow$128K & 16 & 63$\rightarrow$54 G & 18.00$\rightarrow$40.90 \\
Kimi K3: Ulysses16 $\rightarrow$ KCP16 + kv16 & 16K$\rightarrow$512K & 16 & 63$\rightarrow$58 G & 7.78$^{a}$$\rightarrow$45.01 \\
Qwen3.8 (512 experts): Ulysses16 $\rightarrow$ U2 KV8 & 64K$\rightarrow$256K & 16 & 48$\rightarrow$45 G & 42.98 (20.69--71.00)$^{b}$$\rightarrow$162.16 \\
Qwen3.8 (128 experts): Ulysses16 $\rightarrow$ U2 KV8 & 96K$\rightarrow$512K & 16 & 57$\rightarrow$57 G & 555.19 (32.92--1160.37)$^{b}$$\rightarrow$290.70 \\
DeepSeek-V4-Flash: KV-AllGather kv16 $\rightarrow$ KVCmp CP16 & 256K & 16 & 57$\rightarrow$29 GB & 5.3$\rightarrow$2.65 \\
DeepSeek-V4-Flash: KV-AllGather kv16 $\rightarrow$ KVCmp (CP16) & 128K$\rightarrow$512K & 16 & 46$\rightarrow$47 G & 2.63$\rightarrow$6.01 \\
DeepSeek-V4-Flash: KV-AllGather kv16 $\rightarrow$ KVCmp (CP16) & 256K$\rightarrow$512K & 16 & 57$\rightarrow$47 G & -- \\
DeepSeek-V4-Flash: KV-AllGather kv16 $\rightarrow$ KVCmp (CP32) & 256K$\rightarrow$1024K & 16$\rightarrow$32 & 57$\rightarrow$47--49 G & --$\rightarrow$6.7 \\
\midrule
\multicolumn{5}{l}{\textit{Scaling on 4-layer subsets: sequence length and CP degree grow together}} \\
Kimi K3: KCP4 + kv4 $\rightarrow$ KCP16 + kv16 & 64K$\rightarrow$256K & 16 & 44$\rightarrow$43 G & 15.05$\rightarrow$18.47 \\
Qwen3.8: U2 KV2 $\rightarrow$ U2 KV8 & 32K$\rightarrow$128K & 16 & 31$\rightarrow$31 G & 38.07$\rightarrow$54.12 \\
Qwen3.5-35B: CP4 $\rightarrow$ CP16 & 32K$\rightarrow$128K & 16 & 24$\rightarrow$24 G & 7.89$\rightarrow$8.77 \\
\bottomrule
\end{tabular}%
}
\par\raggedright $^{a}$ Mean over steps 5--15. $^{b}$ Baseline step time over steps 5--15: mean (fastest--slowest).
\end{table}
Full-parameter 1024K runs are reported for both Qwen3.5-35B and Qwen3.5-27B, in packed
and fixed-length formats (Table~\ref{tab:qwen35-1024k}). At the same nominal length
the packed runs need more memory, so they use twice as many dies as the
fixed-length runs: 128 against 64 for 35B, and 256 against 128 for 27B.

Table~\ref{tab:other-1024k} reports 1024K runs on five further models:
Qwen3.8-Flash-Next, Kimi K3, GLM-5.3-Flash, and DeepSeek-V4-Flash on two A3
machines, and GLM-5.2 on four A5 machines across cabinets. All five run with
a subset of the model's layers (Table~\ref{tab:layer-subsets}).

Table~\ref{tab:before-after} pairs each optimized run with its baseline. On one
A3 machine, Qwen3.5-35B goes from 16K with Ulysses16 to 128K with U2 KV8, and
memory falls from 63 G to 54 G. Kimi K3 goes from 16K with Ulysses16 to 512K
with KCP16 and KV-AllGather. With 512 experts, Qwen3.8-Flash-Next goes from 64K with Ulysses16
to 256K with U2 KV8; with 128 experts, from 96K to 512K. Its baseline step time
varies over steps 5--15, so the table lists the mean with the fastest and
slowest values. For DeepSeek-V4-Flash at 256K, KVCmp at CP16 uses 29 GB and
2.65 seconds against 57 GB and 5.3 seconds for KV-AllGather at kv16: 28 GB less
memory and half the step time. For Qwen3.8-Flash-Next with 128 experts, the
512K run (Table~\ref{tab:before-after}) uses 16 dies and the 1024K run
(Table~\ref{tab:other-1024k}) 32 dies; both keep 32K tokens per die, and the
1024K run holds half as much model state per die.

The scaling rows of Table~\ref{tab:before-after} grow the sequence length and
the CP degree together on 4-layer subsets of each model. Memory stays at 24 G
for Qwen3.5-35B and 31 G for Qwen3.8-Flash-Next, and moves from 44 G to 43 G
for Kimi K3, while the step time rises in each pair.

Together, these observations support the feasibility of the reported
heterogeneous plans and illustrate the importance of module-specific
communication and memory costs. Numerical agreement was checked at 8K tokens,
with every configuration the 1024K runs enable, against the same run without
CP: loss and gradient norm stayed aligned over 2000 steps.

\section{Related Work}
\label{sec:related}

\paragraph{CP algorithms and systems.} Ring-style blockwise
attention~\cite{liu2023ringattentionblockwisetransformers} and its striped
variant~\cite{brandon2023stripedattentionfasterring} circulate key-value blocks
between ranks; Ulysses~\cite{jacobs2023deepspeedulyssesoptimizationsenabling}
exchanges heads for sequence; LoongTrain~\cite{%
gu2024loongtrainefficienttraininglongsequence} combines both over two dimensions;
USP unifies ring and all-to-all~\cite{fang2024uspunifiedsequenceparallelism}.
More recent systems optimize scheduling, assignment, and degree rather than
semantics: FCP frees block assignment from the ring's rigid
layout~\cite{zhao2026unleashingscalablecontextparallelism}, DCP remaps data and computation
blocks to devices as sequence characteristics vary~\cite{jiang2025dcpaddressinginputdynamism},
ByteScale~\cite{ge2025bytescaleefficientscalingllm} reports 2048K tokens on
more than 12,000 GPUs, and BurstEngine~\cite{sun2025burstengineefficientdistributedframework}
reports over 1M tokens on up to 64 GPUs. Activation
recomputation~\cite{korthikanti2022reducingactivationrecomputationlarge} and
sequence-level activation sharding~\cite{li2022sequenceparallelismlongsequence}
are complementary techniques. These systems address different aspects of
long-sequence execution; our focus is the dependencies of heterogeneous modules
within one model and the conditions for composing them.

\paragraph{Linear attention and state parallelism.} State passing for linear
attention is due to LASP~\cite{sun2024lasp}, which exchanges recurrence state
rather than key-value tensors, and to LASP-2~\cite{sun2025lasp2}, which reduces the
exchange to a single all-gather of intermediate states whose size is independent of
the sequence length and names the memory-state matrix $M$ that we use. Our
implementation follows the KCP variant in FLA~\cite{flashlinearattentioncp}, which
supports several delta-rule variants including the one we target; we contribute the
coupling with head-axis exchange and the composition conditions of Section~\ref{sec:composition}. FlashQLA derives a per-layer CP decision from kernel latency and gate
decay~\cite{lin2026flashqlaefficientcontextparallelism}. It is the closest work
in spirit to our per-module choice, but its criterion is a performance heuristic
over one module family, not a statement of what modules across many families
depend on. StateFlow pipelines recurrent state instead of using CP~\cite{%
zhao2026stateflowsequencepipelineparallelism}, a parallel rather than competing
answer to the same serialization problem. The models themselves are
described in~\cite{kimiteam2025kimilinearexpressiveefficient,%
yang2025gateddeltanetworksimproving,dao2024transformersssmsgeneralizedmodels}.

\paragraph{Sparse and compressed attention.} The model side is well
studied~\cite{%
yuan2025nativesparseattentionhardwarealigned,lu2025mobamixtureblockattention}.
For training, HyScale handles learned sparse attention with on-the-fly top-$k$,
replay of the selection, and decoupled overlap of selection and
attention~\cite{deng2026hyscalescalinglongcontexttraining}, and
SparseBalance addresses the resulting load imbalance~\cite{%
xu2026sparsebalanceloadbalancedlongcontext}. HyScale is the closest work to our
Section~\ref{sec:sparse}. We share its observation that selection, not attention,
is the hard part, and we differ in two ways: we
state the requirement of global selection as a constraint that covers
block-sparse, compressed-KV, and compressed-pool selection rather than the
top-$k$ mechanism alone; and we localize both the query side and the key side
of the indexer, so that per-rank
residency is proportional to the shard plus the selection rather than to the
sequence. We also treat tie-breaking by global position as a correctness
requirement for cross-topology equivalence, not as an implementation detail.

\paragraph{Multimodal and lookup modules.} Cornstarch isolates a frozen tower in its
own pipeline stage and balances token workload across ranks~\cite{%
jang2026efficientdistributedmllmtraining}; heterogeneous-parallelism work divides
communicators across module types~\cite{%
karnati2026heterogeneousparallelismmultimodallarge}; Zellige solves sequence
placement for mixed image-video generation~\cite{%
xiang2026zelligemoldablesequenceplacement}. These works address different
multimodal execution settings; our contract describes image-local dependency and
row-lookup ownership within the same framework. Long-context
multimodal training systems~\cite{chen2024longvilascalinglongcontextvisual,%
shen2025longvitascalinglargemultimodal} motivate the setting.

\paragraph{Hardware context.} Ascend-scale training has been reported for
post-training~\cite{li2026slaitrexfullparameterposttraining,%
lab2026telechatxing4advancingfrontier}, and CP configuration search on Ascend parts
has been studied for dense attention~\cite{%
niu2026efficientscalingllmtraining}. No prior system reports one-million-token
CP for hybrid recurrent-plus-sparse models with multimodal and lookup components
on this platform.
\section{Conclusion}
\label{sec:conclusion}

Context parallelism should be chosen per module according to the sequence its
correct computation relies on and its ownership requirements. Different module
families admit different exact schemes, whose communication and memory costs
depend on the model, workload, and topology.
Composing them requires the conditions of Section~\ref{sec:composition}. Cross-rank
CP choices determine cross-rank dependencies, while local chunking, offload,
recomputation, and bounded operator workspaces limit peak memory within a rank.

The reported runs reach one million tokens by matching the partitioning scheme
to each model's structure: plans that select a scheme for each module
reach 1024K within 30--60 GB per rank. At equal sequence length
the module-specific plan halves memory and step time: 29 GB and 2.65 s against
57 GB and 5.3 s on DeepSeek-V4-Flash at 256K. These observations support
the practical importance of matching strategies to modules and controlling local
peaks.

\bibliographystyle{plain}
\bibliography{refs}

\end{document}